\documentclass[letterpaper]{article}
\usepackage{aaai2027}
\usepackage[hyphens]{url}
\usepackage{graphicx}
\usepackage{natbib}
\usepackage{caption}
\usepackage{amsmath}
\usepackage{amssymb}
\usepackage{booktabs}

\title{InquiryDx: Diagnostic-State-Guided \\ Active Evidence Acquisition for Clinical Diagnosis}
\author{Wanle Zhong, Keman Huang\protect\thanks{Corresponding author.}, Xiaoyong Du}
\affiliations{School of Information, Renmin University of China, Beijing, China\\
\{wanle, keman, duyong\}@ruc.edu.cn}

\begin{document}
\maketitle

\begin{abstract}
Large language models (LLMs) reason well over fixed case narratives, while recent medical agents extend diagnosis to multi-turn inquiry. Yet clinical diagnosis under incomplete information requires more than sustaining a dialogue. It couples two evolving processes: eliciting high-value evidence and revising the diagnostic hypotheses that determine what to ask next. Because each answer reshapes the differential, effective inquiry must adapt across rounds; indiscriminate questioning instead increases interaction and computational costs without necessarily reducing diagnostic uncertainty. We present InquiryDx, an inquiry-centered system that closes this loop in a case-record-conditioned patient-agent environment, where hidden record evidence is revealed only through targeted questions. The Clinical Inquirer first learns reliable consultation behavior through supervised fine-tuning and is then optimized with multi-turn group relative policy optimization (GRPO), using complementary process- and outcome-level rewards to promote diagnosis-relevant and efficient question selection. After each consultation, a retrieval-supported, delta-aware multidisciplinary diagnostic team with lightweight refinement inspired by genetic algorithms (GA-MDT) audits newly acquired evidence and contradictions, updates the ranked differential and unresolved gaps, and distills the highest-priority information need into feedback for the next round. Across 1,664 cases from three long-form clinical collections, InquiryDx achieves the best top-1 accuracy and average rank among the compared methods: its pooled top-1 accuracy reaches 59.80\%, 21.82 percentage points above the strongest external baseline. Relative to MEDDxAgent, it uses 65.5--68.5\% fewer clinical questions and 3.6--14.6\% fewer test-time tokens. Paired evidence replay further separates evidence utility from backend capability: with the diagnostic backends frozen, evidence collected by InquiryDx yields 14.0--20.5 points higher Acc@1 than MEDDxAgent evidence. Together, these results show that diagnostic-state-guided inquiry improves both diagnostic quality and evidence-acquisition efficiency under incomplete information.
\end{abstract}

\begin{links}
    \link{Code}{https://github.com/keman-ruc/InquiryDx}
\end{links}

\section{Introduction}
\label{sec:introduction}

Large language models (LLMs) have become capable medical reasoners, achieving strong performance on medical question answering and long-form case analysis \cite{singhal2025medpalm,wang2025gpt5,qiu2025medrbench,zhu2026diagnosisarena}. Most evaluations, however, present the relevant case evidence as an already assembled narrative. Clinical diagnosis often begins before such a narrative exists: only part of the history is visible, and additional symptoms, examinations, laboratory tests, imaging, or pathology findings emerge through interaction. In this setting, diagnosis requires not only interpreting observed evidence, but also deciding which missing patient-specific evidence to acquire next.

Interactive clinical systems address this problem by allowing models to request missing information. MediQ asks for additional context when the initial case is insufficient, while MEDDxAgent uses explicit history-taking goals to drive iterative evidence collection \cite{li2024mediq,rose2025meddxagent}. More recent work learns the inquiry policy itself through self-play or reinforcement learning \cite{tu2025amie,feng2025doctoragentrl,lai2026doctorr1}. These studies establish that inquiry policies can be learned, but do not resolve a central dependency: the utility of a question changes with the current differential. Each answer revises the competing diagnoses and the information needed to separate them. Without corresponding state feedback, a fluent inquiry policy may continue to follow an erroneous or outdated hypothesis, eliciting low-yield evidence while compounding diagnostic error and interaction cost \cite{hsu2026medaction,chen2023bianque}.

This dependency changes the role of the diagnostic backend. Multi-agent diagnostic systems combine role-specialized clinical judgments \cite{tang2024medagents,kim2024mdagents,chen2026rareagents}, while evidence-grounded reasoning links diagnostic hypotheses to traceable medical support \cite{zhao2026deeprare}. In multi-round inquiry, however, the backend must do more than produce a final diagnosis: it must determine how newly acquired evidence changes the differential and which unresolved uncertainties are worth pursuing next \cite{chen2025cod}. Effective multi-round inquiry therefore requires an efficient policy and an evidence-grounded diagnostic state that provides actionable feedback across rounds.

We introduce \textbf{InquiryDx}, an inquiry-centered system for diagnostic-state-guided active evidence acquisition. A case-record-conditioned patient agent provides an information-bounded interaction environment. The Clinical Inquirer first acquires consultation behavior through supervised fine-tuning (SFT) and is then optimized with multi-turn group relative policy optimization (GRPO) \cite{shao2024deepseekmath}; complementary process- and outcome-level rewards promote diagnosis-relevant questions while discouraging inefficient use of the interaction budget. After each consultation, a retrieval-supported, delta-aware multidisciplinary diagnostic team with lightweight refinement inspired by genetic algorithms (GA-MDT) audits newly acquired evidence and contradictions, updates unresolved evidence gaps, and converts the remaining information need into compact feedback. The Clinical Inquirer conditions its next-round questions on the cumulative history and this feedback, closing the loop between evidence acquisition and diagnostic-state revision.

Across 1,664 cases from three collections, InquiryDx achieves the best top-1 accuracy and average rank, reaching 59.80\% pooled Acc@1---21.82 points above the strongest external baseline---while using 65.5--68.5\% fewer questions and 3.6--14.6\% fewer test-time tokens than MEDDxAgent. In frozen-backend replay, InquiryDx evidence gains 14.0--20.5 Acc@1 points over MEDDxAgent evidence.

Our contributions are threefold:
\begin{itemize}
    \item We formulate incomplete-information diagnosis as active evidence acquisition and train a Clinical Inquirer via SFT and multi-turn GRPO with process and outcome rewards.
    \item We connect inquiry and diagnosis through explicit state feedback: a delta-aware GA-MDT audits cross-round evidence changes, updates hypotheses and unresolved gaps, and returns the next-round information need.
    \item We evaluate diagnostic quality, interaction cost, and computational cost across three clinical collections and compare inquiry policies through frozen-backend replay.
\end{itemize}

\section{Related Work}
\label{sec:related-work}

\paragraph{LLMs for Clinical Diagnosis and Active Inquiry.} LLM use in medical reasoning and health assistance has expanded rapidly \cite{openai2024gpt4o,ultramedical2024,costagomes2025copilot,costagomes2026health}. On static medical QA benchmarks such as MedQA and related evaluation sets \cite{jin2021medqa,pal2022medmcqa,jin2019pubmedqa,hendrycks2021mmlu}, contemporary models perform strongly and, under some conditions, match or surpass human experts \cite{wang2025gpt5,singhal2025medpalm}. Clinical practice is not static: diagnosis begins with incomplete information and proceeds through repeated evidence collection and hypothesis revision \cite{qiu2025medrbench,almansoori2025medagentsim,zhao2026deeprare,baniharouni2025lacdm}.

This mismatch has motivated interactive systems that actively request missing evidence. MediQ allows a model to ask for additional context when the initial case description is insufficient \cite{li2024mediq}, whereas MEDDxAgent uses explicit history-taking goals to drive iterative information collection \cite{rose2025meddxagent}. These approaches study inquiry under relatively controlled assumptions about what may be requested and how missing evidence is revealed. More recent work directly learns the inquiry policy: DoctorAgent-RL and Doctor-R1 optimize multi-turn consultation through reinforcement learning \cite{feng2025doctoragentrl,lai2026doctorr1}, while AMIE develops diagnostic dialogue capabilities through self-play \cite{tu2025amie}.

Yet introducing an inquiry loop does not by itself guarantee an accurate diagnosis. Under incomplete evidence, multiple hypotheses compete for support, coupling two evolving processes: each question changes what can be inferred, and the revised differential should determine where the remaining query budget is spent. If the policy does not track these hypothesis updates, fluent questions may still provide little discriminatory evidence. Learning efficient, logically coherent inquiry under a multi-turn budget therefore remains challenging \cite{hsu2026medaction,chen2023bianque}.

\paragraph{Medical Agent Frameworks for Evidence-Grounded Diagnosis.} Medical agents now span diverse clinical tasks \cite{zhu2025medagentboard,hu2026landscape}, including reasoning over electronic health records \cite{shi2024ehragent,li2025caread} and medical images \cite{li2024mmedagent,mao2025ctagent}. In diagnosis, multi-agent collaboration has received particular attention for combining complementary perspectives. MedAgents and MDAgents organize role-specialized agents for collaborative medical reasoning \cite{tang2024medagents,kim2024mdagents}, while RareAgents coordinates a multidisciplinary team with memory, tools, and heterogeneous information sources for rare-disease diagnosis \cite{chen2026rareagents}. These systems illustrate how role specialization and collective deliberation can help integrate complex clinical evidence.

Nevertheless, LLMs can still produce confident, medically plausible claims that are unsupported or clinically incorrect during medical reasoning \cite{pal2023medhalt,hager2024limitations}. Such errors make traceable support for diagnostic hypotheses essential. DeepRare follows this direction by linking ranked diagnoses to verifiable literature, guidelines, and related cases \cite{zhao2026deeprare}.

For multi-round inquiry, evidence grounding is also differential and iterative. A finding is valuable insofar as it distinguishes among competing diseases with similar presentations, as made explicit by Chain-of-Diagnosis \cite{chen2025cod}. Across rounds, newly observed evidence should revise the differential, while unresolved gaps should guide subsequent evidence collection. Coherent inquiry therefore requires tracking not only the evolving hypotheses, but also their supporting evidence and remaining uncertainties.

\section{Method}
\label{sec:method}

\subsection{Task Formulation and Overview}
\label{sec:overview}

Given a structured case record $E^{*}$, from which the target diagnosis and its aliases have been removed, we partition it into initially visible evidence $E_0$ and latent evidence $E_{\mathrm{lat}}$, where $E^{*}=E_0\cup E_{\mathrm{lat}}$ and $E_0\cap E_{\mathrm{lat}}=\varnothing$, and store the target diagnosis separately as $y$. The inquiry policy observes only $E_0$ and progressively revealed evidence, never $E_{\mathrm{lat}}$ or $y$, and seeks to narrow the differential diagnosis under a bounded interaction budget. The objective is to improve the final diagnostic ranking while controlling both patient questions and test-time LLM use. After each consultation, the updated diagnostic state guides subsequent questions.

At step $j$ of round $t$, $H_{t,j}$ contains $E_0$ and all prior questions and answers. Feedback $M_{t-1}$ identifies the highest-priority unresolved gap without revealing the diagnostic ranking. It is empty in round one. The inquirer $\pi_{\theta}$, trained from Doctor-R1-8B via SFT and GRPO, samples each action as follows:
\begin{equation}
a_{t,j}\sim\pi_{\theta}(\cdot\mid H_{t,j},M_{t-1}).
\label{eq:policy}
\end{equation}
The action space contains $\operatorname{Ask}(q)$ and $\operatorname{Consult}$. $\operatorname{Ask}(q)$ submits one question and appends the response to $H_{t,j}$; $\operatorname{Consult}$ sends the cumulative visible history to the diagnostic module, which produces ranked diagnoses $D_t$, unresolved evidence gaps $G_t$, and a concise next-round recommendation $M_t$. Only $M_t$ is exposed to the inquirer.

\begin{figure*}[t]
    \centering
    \includegraphics[width=0.99\textwidth]{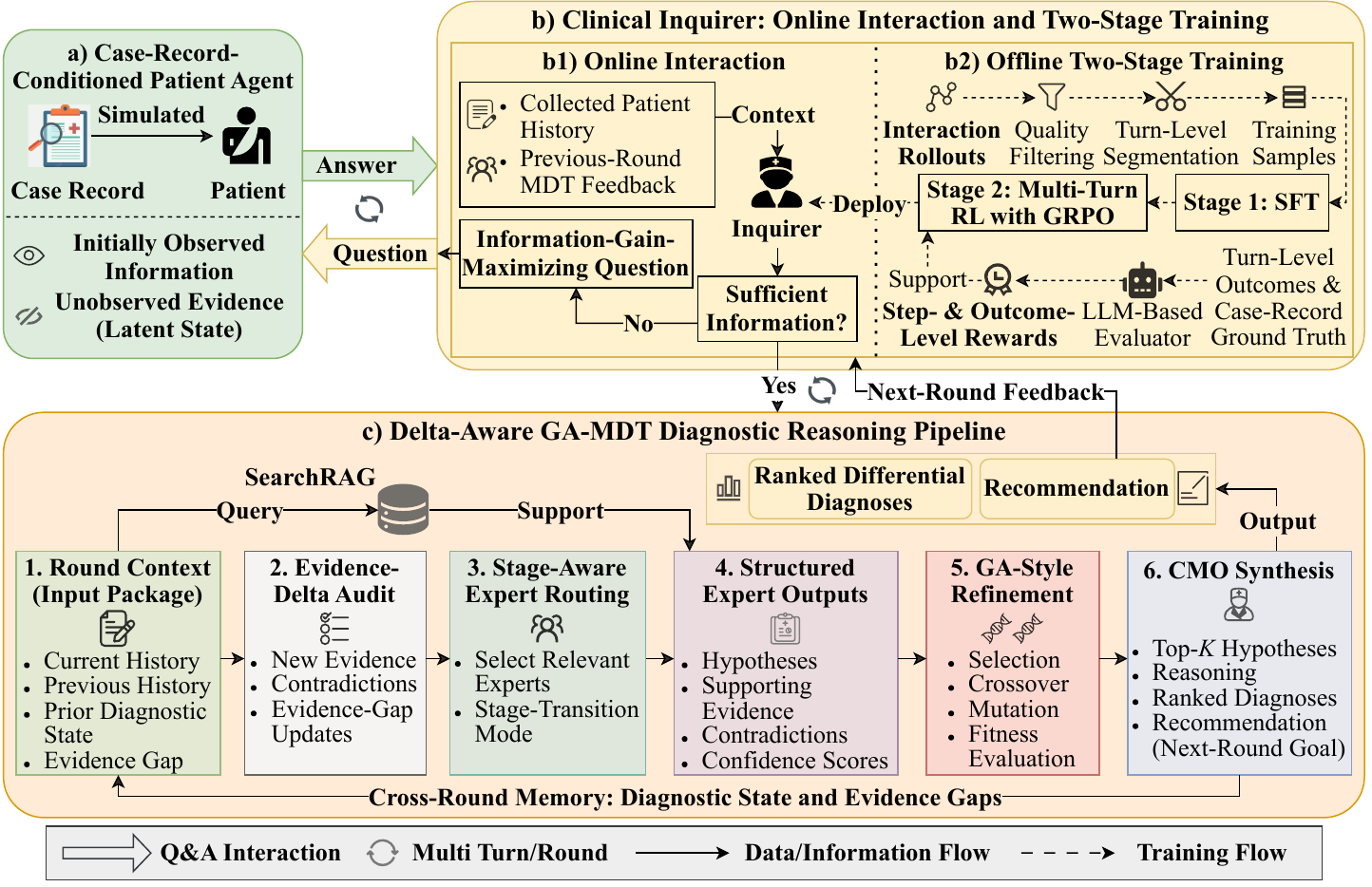}
    \caption{Overview of InquiryDx. (a) A case-record-conditioned patient agent separates initially visible information from latent evidence. (b) The Clinical Inquirer is trained through trajectory filtering, turn-level segmentation, supervised fine-tuning, and GRPO, and is then deployed for multi-round evidence acquisition. (c) A delta-aware multidisciplinary diagnostic team with lightweight GA-style hypothesis refinement (GA-MDT) audits evidence changes, routes stage-relevant experts, refines diagnostic hypotheses, and synthesizes ranked diagnoses and a recommendation for the next round.}
    \label{fig:framework}
\end{figure*}

Figure~\ref{fig:framework} shows the resulting loop: the Clinical Inquirer asks or consults in a controlled patient environment, and delta-aware GA-MDT converts new evidence into an updated differential and the next information need.

\subsection{Case-Record-Conditioned Patient Agent}
\label{sec:patient}

The patient agent controls progressive evidence disclosure. It holds $E^{*}$ but initially reveals only $E_0$; given question $q_{t,j}$, the fixed policy $P_{\phi}$ (GPT-5.4-mini) locates relevant symptoms, signs, laboratory findings, imaging, pathology, or genetic results in the record and generates response $u_{t,j}$:
\begin{equation}
\begin{aligned}
u_{t,j}&\sim P_{\phi}(\cdot\mid E^{*},H_{t,j},q_{t,j}),\\
H_{t,j+1}&=H_{t,j}\oplus(q_{t,j},u_{t,j}),
\end{aligned}
\label{eq:patient}
\end{equation}
where $\oplus$ appends the exchange to the visible history. Conditioning on $H_{t,j}$ resolves references to earlier exchanges, while every disclosed fact must remain grounded in $E^{*}$; absent information is reported as unavailable rather than inferred. Each query must target one symptom, history item, examination, or test result. Requests for the complete record, all tests or findings, or multiple unrelated evidence categories return no case facts and still consume the query budget. The complete record is thus converted into a partially observable environment in which useful case evidence must be recovered through focused questions.

\subsection{Clinical Inquirer}
\label{sec:inquirer}

\paragraph{Online Inquiry Policy.} At the beginning of each round, the Clinical Inquirer receives the cumulative history and a recommendation describing the highest-priority unresolved need. As new answers enter the history, it selects either one open-ended question or $\operatorname{Consult}$. Questions aim to distinguish leading hypotheses or resolve a critical gap; consultation submits the full visible history to delta-aware GA-MDT.

\paragraph{Two-Stage Policy Learning.} The two stages serve complementary purposes: SFT establishes reliable questioning and consultation behavior, whereas GRPO optimizes evidence value, diagnostic return, and inquiry efficiency. The teacher pool contains case-level-disjoint training portions of MedR-Bench and DiagnosisArena, with 250 cases each. Failed three-round trajectories are retried with another teacher among GPT-5.4, Claude Opus 4.6, and Gemini 3.1 Pro, yielding 324 successful and 176 unsuccessful trajectories.

Starting from Doctor-R1-8B \cite{lai2026doctorr1}, SFT uses the 324 successful trajectories, split by case into 292 training and 32 validation trajectories; policy decision steps yield 2,386 context--next-action examples. It teaches the action protocol, how to turn an evidence gap into a concrete question, and when to consult, initializing policy optimization.

Multi-turn GRPO starts from the SFT checkpoint. To broaden policy states, the reinforcement-learning pool adds 472 difficult PMC-Patients trajectories \cite{zhao2023pmcpatients} to the 500 teacher trajectories, producing 324 successful and 648 unsuccessful trajectories at a $1{:}2$ ratio. The 972 trajectories are split by case into 876 training and 96 validation trajectories, then segmented into 2,628 and 288 contexts sampled at the start of the three fixed consultation rounds. Each retains the cumulative history and preceding diagnostic feedback; a rollout optimizes the multi-question inquiry episode within that round.

GRPO samples eight rollouts per context. Both stages train low-rank adaptation (LoRA) adapters for three epochs on one NVIDIA H20; complete settings appear in the appendix.

\paragraph{Process and Outcome Rewards.} A terminal correctness signal alone cannot distinguish targeted evidence acquisition from a fortunate final guess, nor can it promptly discourage redundant or off-target questions. We therefore combine step-level process rewards with a terminal outcome reward.

Suppressing the round index, an LLM evaluator scores clinical targeting $s_j^{\mathrm{tar}}$ and non-redundancy $s_j^{\mathrm{nr}}$ from the pre-question context and $q_j$, then scores the elicited facts for evidence novelty $g_j^{\mathrm{new}}$ and differential narrowing $g_j^{\mathrm{sep}}$. The first pair evaluates whether the question addresses the current diagnostic uncertainty without repeating known information; the second measures whether its answer adds new evidence and separates competing diagnoses. The process reward is
\begin{equation}
\begin{aligned}
r_j^{\mathrm{proc}}={}&\lambda_{\mathrm q}
(\alpha_{\mathrm{tar}}s_j^{\mathrm{tar}}+
 \alpha_{\mathrm{nr}}s_j^{\mathrm{nr}})\\
&+\lambda_{\mathrm g}
(\alpha_{\mathrm{new}}g_j^{\mathrm{new}}+
 \alpha_{\mathrm{sep}}g_j^{\mathrm{sep}})
+v_j-c_{\mathrm{step}},
\end{aligned}
\label{eq:process-reward}
\end{equation}
where each pair of $\alpha$ weights sums to one, nonnegative $\lambda_{\mathrm q}$ and $\lambda_{\mathrm g}$ scale the two groups, and $c_{\mathrm{step}}>0$ charges each patient question. Question scores lie in $[-1,1]$ and evidence-gain scores in $[0,1]$. Unanswerable but appropriate questions receive zero evidence-gain scores; targeting and non-redundancy still follow from the pre-question context and question. Repeated and off-target questions receive low non-redundancy and targeting scores. The term $v_j\leq0$ penalizes clinical-safety violations and is otherwise zero.

The outcome reward measures diagnostic improvement. A label-conditioned evaluator applies diagnostic readiness $d(H,y)\in[0,1]$ to the starting and terminal histories. It observes the history and target, but no model-generated candidates, and assesses whether the evidence supports $y$ and distinguishes major alternatives. The training backend independently produces the terminal ranking. For target rank $\ell$, we use truncated reciprocal-rank utility
\begin{equation}
U_K(\ell)=
\begin{cases}
1/\ell, & \ell\leq K,\\
0, & \ell>K.
\end{cases}
\label{eq:rank-utility}
\end{equation}
We use the same list size $K$ for reward truncation, local expert differentials, and final output.

The evaluator also assigns an evidence-support score $s_i^{\mathrm{sup}}\in[-1,1]$, indicating whether the terminal ranking is justified by the visible case evidence. Let $C_i$ indicate exhaustion of the question budget before $\operatorname{Consult}$. \mbox{The terminal reward is}
\begin{equation}
\begin{aligned}
r_i^{\mathrm{out}}={}&\gamma_{\Delta}
[d(H_i^{\mathrm{final}},y)-d(H_i^{\mathrm{start}},y)]
+\gamma_{\mathrm r}U_K(\ell_i)\\
&+\gamma_{\mathrm s}s_i^{\mathrm{sup}}-\eta C_i,
\end{aligned}
\label{eq:outcome-reward}
\end{equation}
where nonnegative $\gamma_{\Delta}$, $\gamma_{\mathrm r}$, and $\gamma_{\mathrm s}$ sum to one and weight diagnostic-state improvement, rank utility, and evidence support; $\eta$ weights the budget-exhaustion penalty. For $J_i$ queries, $R_i=\sum_{j=1}^{J_i}r_{i,j}^{\mathrm{proc}}+r_i^{\mathrm{out}}$. The target $y$ is used only for offline labels and rewards, never as a patient-agent or policy observation. GPT-5.4 evaluates all rewards at temperature 0.

\subsection{Diagnostic-State Feedback with Delta-Aware GA-MDT}
\label{sec:ga-mdt}

At each consultation, delta-aware GA-MDT maintains diagnostic state and returns the evidence needs that should guide the next round. Rather than regenerating a diagnosis from scratch, it compares newly acquired evidence with the previous state, adapts expert perspectives, refines candidate hypotheses, and identifies the remaining uncertainty through the six stages in Figure~\ref{fig:framework}(c).

\paragraph{Round Context.} At round $t$, the module receives cumulative history $H_t$, previous history $H_{t-1}$, diagnostic state $S_{t-1}$, and unresolved gaps $G_{t-1}$. Comparing $H_t$ with $H_{t-1}$ separates newly acquired facts from the evidence already considered. The diagnostic state stores the prior ranking, structured hypotheses, and their evidence status, while the gap state records the information still needed to distinguish plausible diagnoses.

SearchRAG queries PubMed using uncovered concepts in the visible history and retained search terms. An offline evaluation-only decontamination step uses held-out metadata to remove source identifiers, near-duplicate records, and articles that directly disclose the target diagnosis; it lies outside the inquiry policy and deployable retrieval pipeline. The remaining abstracts provide general differential and examination knowledge, not case evidence.

\paragraph{Evidence-Delta Audit.} The interaction layer resolves elliptical answers such as ``yes,'' ``no,'' and ``not recorded'' against their questions, normalizes them into self-contained patient facts, marks each fact as present, absent, or unavailable, and collects the result in $\Delta E_t$. A structured LLM auditor then combines $\Delta E_t$, $S_{t-1}$, and $G_{t-1}$:
\begin{equation}
Z_t=\mathcal A_{\omega}(\Delta E_t,S_{t-1},G_{t-1})
=(N_t,X_t,B_t,T_t).
\label{eq:delta-audit}
\end{equation}
$N_t$ records newly acquired diagnostic evidence; $X_t$ identifies contradictions to earlier hypotheses; $B_t$ marks each gap as resolved, unresolved, or unavailable; and $T_t$ promotes, retains, demotes, or eliminates historical hypotheses. Every state change cites a corresponding fact in $\Delta E_t$, making the audit traceable and allowing $Z_t$ to guide routing, hypothesis filtering, and CMO synthesis.

\paragraph{Stage-Aware Expert Routing.} Hypothesis transitions, new evidence types, and remaining gaps determine the expert set. Unresolved or demoted hypotheses trigger challenging perspectives, whereas promoted or retained hypotheses trigger confirmatory ones. Evidence modalities select corresponding specialties; the first round selects complementary experts from the initial presentation.

\paragraph{Structured Expert Analysis.} Each expert produces a structured diagnostic hypothesis
\begin{equation}
h_e=(d_e,\mathcal E_e^{+},\mathcal E_e^{-},\mathcal U_e,
\mathcal D_e,p_e,s_e),
\label{eq:expert-hypothesis}
\end{equation}
where $\mathcal D_e$ contains exactly $K$ candidates with normalized confidence distribution $p_e$ and primary diagnosis $d_e\in\arg\max_{d\in\mathcal D_e}p_e(d)$. $\mathcal E_e^{+}$, $\mathcal E_e^{-}$, and $\mathcal U_e$ record supporting, contradictory, and missing evidence, while $s_e\in[0,1]$ summarizes how strongly the hypothesis is supported by the visible case. Consistent historical hypotheses remain in the candidate population, whereas hypotheses eliminated by the audit are removed before refinement.

\paragraph{Lightweight GA-Style Hypothesis Refinement.} We treat structured diagnostic hypotheses as a candidate population and perform one generation of constrained hypothesis search through selection, crossover, and mutation \cite{holland1975adaptation}. The internal fitness of hypothesis $h_e$ is
\begin{equation}
\begin{aligned}
f(h_e)={}&w_{\mathrm e}s_e
+w_{\mathrm c}\max_{d\in\mathcal D_e}p_e(d)
+w_{\mathrm u}\frac{1}{1+\mathcal H(p_e)},\\
&w_{\mathrm e},w_{\mathrm c},w_{\mathrm u}\geq0,\qquad
w_{\mathrm e}+w_{\mathrm c}+w_{\mathrm u}=1,
\end{aligned}
\label{eq:fitness}
\end{equation}
where $\mathcal H(p_e)$ is base-2 entropy. The terms measure evidence support, leading-diagnosis confidence, and distributional concentration; normalized weights keep fitness in $[0,1]$.

The two highest-fitness hypotheses become parents. Semantic crossover combines compatible arguments while removing conflicts with new evidence; mutation generates an alternative interpretation of the evidence delta or explores a diagnostic blind spot. The two parents and two offspring are parsed and rescored as the next generation; if only one parent remains valid, mutation restores diversity.

\paragraph{CMO Synthesis and Cross-Round Memory.} The Chief Medical Officer (CMO) synthesizes the fitness-ordered hypotheses, evidence delta, and unresolved gaps into a top-$K$ ranking $D_t$, its rationale, and a next-step recommendation. Fitness controls parent selection and presentation order, but the CMO determines the final disease ranking by comparing all hypotheses against the currently visible evidence. The ranking, hypothesis-level evidence, and transitions form $S_t$, while unresolved needs form $G_t$. The highest-priority gap is distilled into recommendation $M_t$, turning the uncertainty left by consultation into the next evidence-acquisition target.

\section{Experiments}
\label{sec:experiments}

We evaluate whether InquiryDx improves diagnosis under incomplete information while controlling patient interaction and test-time LLM use. All methods start from the same initial evidence, and interactive methods share the same patient environment, query scope, and interaction budget.

\subsection{Experimental Setup}

\paragraph{Datasets and Evidence Construction.} The three test sources contain long, staged clinical narratives that combine demographics, presenting complaints, histories, physical findings, and multiple forms of diagnostic testing. Their internal structure supports a clinically meaningful separation between initially visible information and evidence revealed later in the diagnostic process.

\textbf{MedR-Bench (Diagnosis).} Among its 957 diagnostic cases \cite{qiu2025medrbench}, 250 are reserved for inquirer training. Ten of the remaining 707 concatenate two cases and are excluded before any method is run, leaving 697 test cases. Demographics, chief complaint, history of present illness, other histories, and physical examination form initial evidence; laboratory, imaging, pathology, genetic, and other ancillary tests remain latent.

\textbf{DiagnosisArena.} Among its 915 cases collected from ten high-impact journals across 28 specialties \cite{zhu2026diagnosisarena}, 250 are reserved for inquirer training and the other 665 for testing. \emph{Case Information} provides initial evidence, while \emph{Physical Examination} and \emph{Diagnostic Tests} remain latent.

\textbf{Rare-disease cases.} We use all 302 cases from the collection introduced for multi-agent diagnostic dialogue \cite{li2023mac}. Basic information, symptom timeline, and history form initial evidence; physical findings, available tests, and subsequent workup remain latent.

Each case is mapped to $(E_0,E_{\mathrm{lat}},y)$ after removing final-diagnosis fields, standardizing missing values and section structure, and redacting direct target mentions. The patient environment holds the complete label-free record and reveals a latent fact only when its corresponding information is queried. Exact mappings, exclusions, and leakage checks appear in the appendix.

\begin{table}[t]
\centering
{\small
\setlength{\tabcolsep}{2pt}
\begin{tabular*}{\columnwidth}{@{\extracolsep{\fill}}lcccc@{}}
\toprule
\multicolumn{1}{c}{\textbf{Method}} & \textbf{MedR} & \textbf{Arena} & \textbf{Rare} & \textbf{All} \\
\midrule
\multicolumn{5}{l}{\emph{Direct diagnosis}} \\
UltraMedical-8B & 17.50/3.29 & 13.23/3.46 & 12.58/3.47 & 14.90/3.39 \\
Qwen3-8B & 26.54/2.96 & 14.29/3.32 & 14.24/3.37 & 19.41/3.18 \\
GPT-5.4 & 33.86/2.77 & 27.22/3.00 & 30.13/2.83 & 30.53/2.87 \\
DeepSeek-V4-Pro & 33.00/2.80 & 25.26/3.01 & 28.48/2.93 & 29.09/2.91 \\
Gemini-3.5-Flash & 36.15/2.67 & 29.92/2.91 & 32.78/2.76 & 33.05/2.78 \\
\midrule
\multicolumn{5}{l}{\emph{Static multi-agent diagnosis}} \\
MedAgents & 33.00/2.68 & 24.21/2.98 & 28.81/2.85 & 28.73/2.83 \\
MDAgents & 32.28/2.73 & 23.01/3.09 & 27.48/2.88 & 27.70/2.90 \\
\midrule
\multicolumn{5}{l}{\emph{Interactive diagnosis}} \\
Doctor-R1-8B & 37.16/2.66 & 25.26/3.01 & 30.13/2.91 & 31.13/2.84 \\
MEDDxAgent & 47.06/2.34 & 26.17/2.97 & \underline{\textit{43.05/2.45}} & 37.98/2.61 \\
\midrule
\multicolumn{5}{l}{\emph{InquiryDx variants}} \\
InquiryDx-Single & \underline{\textit{56.24/2.11}} & \underline{\textit{33.98/2.81}} & 34.44/2.73 & \underline{\textit{43.39/2.50}} \\
\textbf{InquiryDx} & \textbf{70.73/1.69} & \textbf{52.03/2.20} & \textbf{51.66/2.31} & \textbf{59.80/2.01} \\
\bottomrule
\end{tabular*}}
\caption{Diagnostic performance on three test collections. MedR, Arena, and Rare denote MedR-Bench, DiagnosisArena, and the rare-disease collection. Cells report Acc@1 (\%) / Avg. Rank; All is the case-level micro-average over 1,664 cases. Boldface and underlined italics denote the best and second-best results.}
\label{tab:main-results}
\end{table}

\paragraph{Baselines.} Baselines represent three alternatives to InquiryDx: strong single models, multi-agent reasoning over fixed evidence, and existing interactive diagnostic systems.

\emph{Direct diagnosis} includes UltraMedical-8B \cite{ultramedical2024}, Qwen3-8B \cite{yang2025qwen3}, GPT-5.4, DeepSeek-V4-Pro, and Gemini-3.5-Flash, all observing only $E_0$.

\emph{Static multi-agent diagnosis} includes MedAgents \cite{tang2024medagents} and MDAgents \cite{kim2024mdagents}, retaining their collaboration structures while every agent observes only $E_0$.

\emph{Interactive diagnosis} includes Doctor-R1-8B \cite{lai2026doctorr1}, an RL-trained end-to-end inquiry-and-diagnosis model that controls its own questions and stopping point, and MEDDxAgent \cite{rose2025meddxagent}, a modular history-taking, knowledge-retrieval, and differential-diagnosis framework. All methods retain their native workflows in the shared patient environment under the same cap of three rounds and five patient questions per round; no method-specific inquiry constraint or minimum question count is imposed. \emph{InquiryDx-Single} is an internal control that retains our Clinical Inquirer and cross-round protocol, while using the inquirer itself as the sole diagnostic model to produce ranked diagnoses and next-round feedback.

\begin{figure*}[t]
    \centering
    \includegraphics[width=\textwidth]{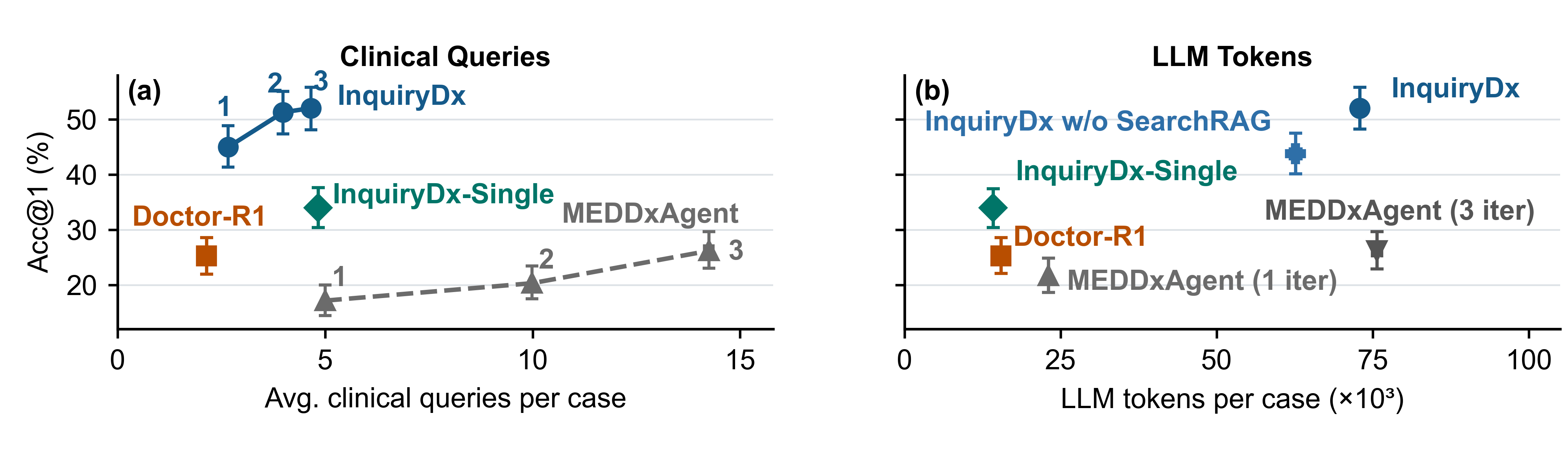}
    \caption{Performance--cost trade-offs on DiagnosisArena ($n=665$). (a) Acc@1 versus cumulative patient questions after rounds 1--3. (b) Acc@1 versus total input and output LLM tokens. Error bars denote 95\% bootstrap confidence intervals over test cases (5,000 resamples).}
    \label{fig:cost}
\end{figure*}

\paragraph{Metrics.} We measure top-1 accuracy and average target rank. Under method blinding and temperature zero, Gemini 3.1 Pro and Claude Opus 4.6 independently judge target--candidate equivalence, and DeepSeek-V4-Pro adjudicates disagreements. All methods return $K=3$ ranked diagnoses. For case $i$, let $\ell_i$ be the first matched position in $\hat D_i=(\hat d_{i,1},\ldots,\hat d_{i,K})$; following MEDDxAgent \cite{rose2025meddxagent}, an absent target receives $\ell_i=K+1$:
\begin{equation*}
\operatorname{Acc}@k=\frac{1}{N}\sum_{i=1}^{N}\mathbb{I}(\ell_i\le k),
\qquad
\operatorname{AvgRank}=\frac{1}{N}\sum_{i=1}^{N}\ell_i .
\end{equation*}
Higher Acc@1 and lower Avg. Rank are better. Avg. Q counts each patient question equally, regardless of expense, risk, delay, or availability. It measures conversational efficiency, not clinical cost or patient burden. Avg. Tokens sums input and output tokens from test-time LLM calls. On a 200-case audit subset, Gemini 3.1 Pro and Claude Opus 4.6 agree on the four-level target rank in 91.0\% of cases and on top-1 matches in 96.0\%; the corresponding Cohen's kappa values are 0.846 and 0.918.

\paragraph{Evaluation Protocol.} We run each method three times under a fixed configuration and report the mean. All interactive methods share the GPT-5.4-mini patient environment. MedAgents, MDAgents, MEDDxAgent, and all GA-MDT roles use GPT-5.4-mini for diagnostic reasoning. Full model, decoding, and accounting settings appear in the appendix.

\subsection{Overall Diagnostic Performance}

\textbf{InquiryDx achieves the strongest diagnostic performance across all three test collections.} Across 1,664 cases, it reaches 59.80\% Acc@1, 21.82 points above MEDDxAgent, and lowers Avg. Rank from 2.61 to 2.01 (Table~\ref{tab:main-results}). Its collection-level gains over MEDDxAgent are 23.67, 25.86, and 8.61 Acc@1 points and 0.65, 0.77, and 0.14 in average rank. On the rare-disease source excluded from policy training, InquiryDx-Single trails MEDDxAgent, whereas the complete system reaches 51.66\% Acc@1, suggesting that the isolated inquirer is more sensitive to source shift while the complete feedback loop remains beneficial. Relative to its lightweight single-model deployment, the full system gains 14.49, 18.05, and 17.22 Acc@1 points across the collections; because this comparison also upgrades the diagnostic backend from the 8B inquirer to GA-MDT, the roles of individual diagnostic components are isolated by the ablations in Table~\ref{tab:ablations}.

\textbf{The trained inquirer performs substantially better in a closely matched 8B configuration.} Under the same patient environment, interaction budget, and 8B model for both inquiry and diagnosis, InquiryDx-Single improves pooled Acc@1 from Doctor-R1-8B's 31.13\% to 43.39\%, a gain of 12.26 points that reflects policy training together with our cross-round protocol.

\subsection{Clinical Inquiry and Token Consumption}

Figure~\ref{fig:cost} relates diagnostic accuracy to clinical queries and test-time LLM tokens on DiagnosisArena, the collection with the broadest specialty coverage. The left panel follows cumulative multi-round checkpoints; the right compares independently executed configurations.

\textbf{InquiryDx attains higher accuracy with fewer questions throughout the three rounds.} From rounds 1 to 3, it moves from 44.96\% to 52.03\% Acc@1 with 2.66 to 4.66 questions, whereas MEDDxAgent moves from 17.14\% to 26.17\% with 5.00 to 14.25. InquiryDx at round 3 therefore still uses fewer questions than MEDDxAgent at round 1 while achieving 52.03\% rather than 17.14\% Acc@1.

A DiagnosisArena audit found that unavailable-response rates did not favor InquiryDx over either interactive baseline. No method issued a broad record request; full results appear in the appendix.

\textbf{InquiryDx also provides a better accuracy--token trade-off.} InquiryDx-Single reaches 33.98\% Acc@1 with 14.18k tokens, versus Doctor-R1's 25.26\% with 15.46k. InquiryDx without SearchRAG reaches 43.76\% with 62.63k tokens, and the full system reaches 52.03\% with 72.91k, versus MEDDxAgent's 26.17\% with 75.67k. Across test collections, InquiryDx reduces questions by 65.5--68.5\% and tokens by 3.6--14.6\%; complete results appear in the appendix.

\section{Analysis}
\label{sec:analysis}

The ablation and evidence-utility analyses use the first 200 records per collection in input order. Before inference, we excluded five MedR-Bench records combining two patients, leaving 595 cases. Ablation variants share all other settings. These analyses isolate component contributions and compare evidence utility across backends and inquirers.

\subsection{Ablation Study}

\begin{table}[t]
\centering
{\small
\setlength{\tabcolsep}{3.5pt}
\begin{tabular*}{\columnwidth}{@{\extracolsep{\fill}}lccc@{}}
\toprule
\multicolumn{1}{c}{\textbf{Variant}} & \textbf{Acc@1 $\uparrow$} & \textbf{Avg. Rank $\downarrow$} & \textbf{Avg. Q $\downarrow$} \\
\midrule
SFT only & 48.57 & 2.33 & 6.15 \\
w/o process reward & 54.45 & 2.20 & 6.02 \\
w/o diagnostic feedback & 48.91 & 2.36 & 4.45 \\
w/o GA refinement & 51.26 & 2.31 & 5.29 \\
\textbf{Full InquiryDx} & \textbf{56.13} & \textbf{2.12} & \textbf{4.46} \\
\bottomrule
\end{tabular*}}
\caption{Component ablations on 595 cases pooled across the three test collections. Acc@1 is reported in percent; the full system is shown in bold.}
\label{tab:ablations}
\end{table}

\textbf{The ablations distinguish the roles of policy optimization and diagnostic feedback.} With the full diagnostic backend fixed, training the Clinical Inquirer raises Acc@1 from 35.97\% to 56.13\%. Adding GRPO to SFT improves Acc@1 by 7.56 points and average rank by 0.21 with 1.69 fewer questions (Table~\ref{tab:ablations}). Removing the process reward mainly affects inquiry efficiency. Acc@1 drops by 1.68 points, but questions rise from 4.46 to 6.02. Without diagnostic feedback, Acc@1 drops by 7.22 points and average rank worsens by 0.24 at a similar question count. Removing GA refinement loses 4.87 points and adds 0.83 questions, supporting its role in turning accumulated evidence into focused next-round needs. For the same two extra calls per consultation, GA (56.13\% Acc@1, 63.86k tokens per case) outperforms independent sampling (52.44\%, 64.58k) and self-reflection (53.28\%, 76.67k).

\subsection{Utility of Acquired Evidence}

To test whether collected evidence benefits other backends, the Clinical Inquirer conducts one continuous inquiry without intermediate diagnosis or feedback. We append its evidence to $E_0$ and compare frozen GPT-5.4-mini, MedAgents, and MDAgents with their respective $E_0$-only outputs; each paired difference therefore holds the backend fixed.

\begin{table}[t]
\centering
{\small
\setlength{\tabcolsep}{3.5pt}
\begin{tabular*}{\columnwidth}{@{\extracolsep{\fill}}lcccc@{}}
\toprule
\multicolumn{1}{c}{\textbf{Backend}} & \textbf{MedR} & \textbf{Arena} & \textbf{Rare} & \textbf{Mean} \\
\midrule
GPT-5.4-mini & +29.75 & +21.00 & +18.00 & +22.92 \\
MedAgents & +25.50 & +27.00 & +11.50 & +21.33 \\
MDAgents & +31.50 & +21.50 & +15.50 & +22.83 \\
\bottomrule
\end{tabular*}}
\caption{Acc@1 gains (percentage points) after adding the acquired evidence to frozen diagnostic backends. Mean is the unweighted average across test collections.}
\label{tab:transfer}
\end{table}

\textbf{Acquired evidence transfers across diagnostic backends.} Acc@1 improves in all nine backend--collection combinations by 11.50--31.50 points, averaging 22.36, while target rank improves by 0.72. The evidence benefits one single-model and two multi-agent backends beyond InquiryDx.

\textbf{InquiryDx converts the same interaction budget into more diagnostically useful evidence.} On the 200 DiagnosisArena cases of this subset, first-round evidence from Doctor-R1, MEDDxAgent, and InquiryDx yields 30.0\%, 27.0\%, and 41.0\% Acc@1 with GPT-5.4-mini (20.0\% initial), and 28.5\%, 25.0\%, and 45.5\% with MedAgents (18.5\% initial). Relative to MEDDxAgent evidence, InquiryDx gains 14.0 and 20.5 points, respectively (paired McNemar, both $p<.001$), under the same five-question cap.

\section{Conclusion}
\label{sec:conclusion}

We presented InquiryDx, coupling a two-stage-trained Clinical Inquirer with delta-aware GA-MDT feedback for active evidence acquisition under incomplete information. Across three clinical collections, it improves diagnostic quality and evidence-acquisition efficiency. Ablations isolate policy and feedback contributions, while frozen-backend replay shows that its evidence transfers across backends and outperforms interactive baselines. Future work could extend InquiryDx to settings where data-sharing policies and security requirements limit access to clinical evidence \cite{huang2024governance,chen2024lifecycle}.

\section*{Acknowledgments}
This work was supported by the National Natural Science Foundation of China (Grant Nos. 62672497, 62441230), the Scientific Research Innovation Capability Support Project for Young Faculty (Grant No. SRICSPYF-ZY2025001), and the Fundamental Research Funds for the Central Universities and the Research Funds of Renmin University of China (22XNKJ04).

\bibliography{references}
\end{document}